\documentclass{fairmeta}

\usepackage{times}
\usepackage{amsmath}
\usepackage{amssymb}
\usepackage{xspace}
\usepackage{array}
\usepackage{colortbl}
\usepackage{longtable}
\usepackage{pifont}
\usepackage{wrapfig}
\usepackage{etoolbox}
\usepackage{makecell,multirow}
\usepackage{pgfplots}
\pgfplotsset{compat=1.18}
\usetikzlibrary{arrows.meta}
\usepgfplotslibrary{groupplots}

\usepackage{subcaption}
\newcommand{\citepnum}[1]{{\setcitestyle{numbers,square}\citep{#1}}}
\makeatletter
\patchcmd{\WF@putfigmaybe}{\lower\intextsep}{\lower\z@}{}{\PackageWarning{main}{wrapfig patch failed}}
\makeatother
\usepackage{needspace}
\usepackage{tikz}
\usetikzlibrary{arrows.meta,positioning,fit,calc,backgrounds,shapes.misc}


\crefname{table}{Tab.}{Tabs.}
\Crefname{table}{Table}{Tables}
\crefname{figure}{Fig.}{Figs.}
\Crefname{figure}{Figure}{Figures}
\crefname{section}{Sec.}{Secs.}
\Crefname{section}{Section}{Sections}
\crefname{equation}{Eq.}{Eqs.}

\definecolor{plmteal}{HTML}{D1E2DD}   
\definecolor{plmgray}{HTML}{F3F3F3}   
\definecolor{plmtealdark}{HTML}{005953}
\definecolor{moeneutral}{HTML}{969696}

\newcommand{\todo}[1]{}
\newcommand{\xc}[1]{}

\title{Video PageIndex: Deciding Where to Look in Video Understanding}

\author[]{Haixing Dai}
\author[]{Jun Xiao}
\author[]{Xiangjun Fan}
\author[]{Jianpeng Cheng}

\affiliation[]{Meta AI}

\abstract{
Standard vision-language models (VLMs) typically process videos using a fixed budget of frames, routinely missing transient visual evidence and leaving frames samples minutes apart for hour-long inputs. While embedding-based clip retrieval offers a partial workaround for video-question grounding, it ignores narrative structure, prioritizes superficial visual similarity over question semantics, and lacks interpretability. To address these limitations, we introduce Video PageIndex, a training-free framework that pre-indexes videos offline into a structured outline of chapters and short segments, pairing each time window with a concise title and summary. At inference time, an VLM scores every segment description for relevance with a single forward pass, and answers using frames sampled densely within the highest-scoring windows. Across six long-video benchmarks, Video PageIndex improves backbone Muse-Glimmer and Qwen 3.5 family over uniform sampling on every benchmark. Under a 32-frame budget, it raises accuracy by relatively 25\% on CG-Bench and 49\% on TimeScope (up to 3-hour videos); using just 8 frames, it outperforms uniform sampling with 128 frames on LVBench, CG-Bench and TimeScope.  Video PageIndex also outperforms embedding-based frame selection and adaptive keyframe sampling, and in our open-model experiments, retrieving the same number of segments by caption similarity matches VLM scoring, showing that most of the gain comes from the language index itself. Finally, we found that augmenting segment descriptions with explicit spatial grounding (e.g., SAM 3 bounding boxes or object tracking) yields no further benefit, and uniform sampling is just as good when videos are very short or evidence is globally dispersed. Overall, Video PageIndex highlights a simple design principle: structure a video once in language, and let the model decide where to spend its visual budget before inspecting frames closely.}
\date{December 25, 2026}

\begin{document}

\maketitle
\section{Introduction}
\label{sec:intro}
Answering questions about videos of any lengths is fundamentally a needle-in-a-haystack problem: critical evidence often resides in a brief multi-second subtitle or clip, rendering the remainder of an hour-long video largely irrelevant. However, existing VLMs~\citep{qwen25vl,longva} predominantly process videos using a fixed budget of uniformly spaced frames. For an hour-long video sampled at 32 frames, this strategy inspects only one frame every two minutes, leaving the capture of localized evidence almost entirely to chance. This bottleneck is acute on benchmarks such as TimeScope~\citep{timescope}, which inject short target clips into long distractor videos: under a 32-frame uniform budget, we found that the 30B Muse-Glimmer model~\citep{ebrahim2026muse} achieves 99\% accuracy on 1-minute videos, but only 27\% on 3-hour videos. While expanding context windows~\citep{gemini15,longva} and visual token compression~\citep{moviechat,longvu,videochatflash} accommodate higher frame counts, temporal frame sampling remains inherently wasteful, and each additional frame imposes non-trivial computational overhead. 

\begin{figure*}[ht]
\centering
\includegraphics[width=1\linewidth]{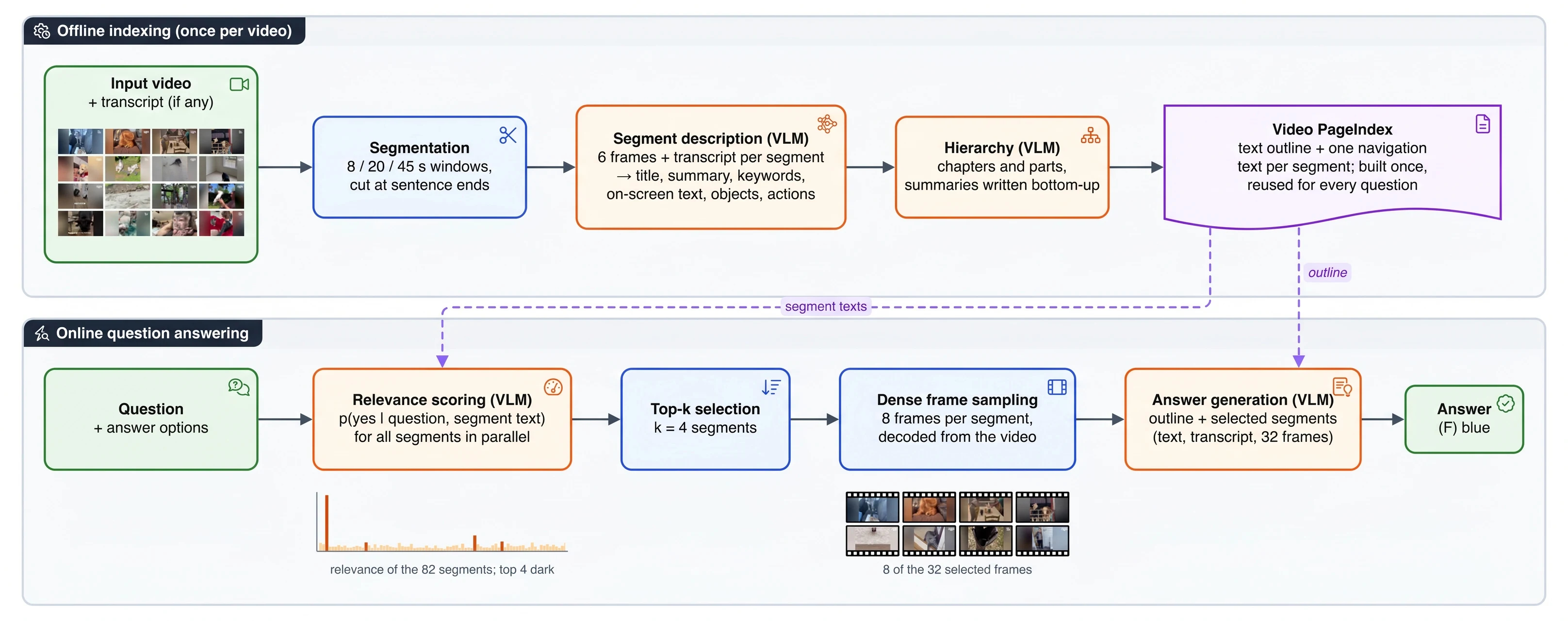}
\caption{Overview of Video PageIndex, including offline indexing and online question answering.}
\label{fig:fig_workflow_drawio}
\end{figure*}

A more scalable paradigm is to first localize where the answer likely resides before inspecting visual details. However, existing query-aware frame selection methods typically score isolated frames against the question using CLIP-style embeddings~\citep{clip,aks,bolt} or learned frame scorers~\citep{sevila,framevoyager}. These approaches inherently ignores the overall narrative structure,
prioritizes superficial visual similarity over question semantics, and lacks interpretability. Alternatively, agentic systems~\citep{videoagent_wang,videoagent_fan,dvd,videoarm} navigate videos interactively; however, their iterative tool invocations incur variable and often prohibitive inference latency. Retrieval over clip captions~\citep{llovi,videorag_luo,videorag_ren} can address visual-only limitations, but still relies on coarse embedding similarity rather than question-aware semantic reasoning.

To overcome these challenges, we introduce \textit{Video PageIndex}, inspired by structured document indexing~\citep{pageindex}. Our core insight is to construct a rich, question-agnostic multimodal index offline, allowing either a language model or a System-One model~\citep{kahneman2011thinking} to reason over the outline efficiently at inference time. Specifically, we partition a video into short segments (8 to 45 seconds), aligned with sentence boundaries when speech transcripts are available. A VLM then generates a structured description for each segment---comprising a title, a concise summary, visible text, and salient entities---conditioned on both visual frames and audio transcripts. At test time, the VLM model itself performs a fast System-One operation~\citep{zhang2025system} to evaluate these segment descriptions in parallel, emitting single-token relevance judgments in a single forward pass. Finally, the VLM answers the query conditioned on the global outline together with dense visual frames sampled strictly within the top-ranked segments, adhering to the original 32-frame budget. Crucially, the entire pipeline is training-free.

We evaluate Video PageIndex across 6 video benchmarks: Video-MME v2~\citep{videomme2}, MLVU~\citep{mlvu}, LongVideoBench~\citep{longvideobench}, LVBench~\citep{lvbench}, CG-Bench~\citep{cgbench}, and TimeScope~\citep{timescope}. Video PageIndex significantly outperforms uniform sampling across all 6 benchmarks ($p < 0.001$). While improvements are steady on balanced datasets such as Video-MME v2 (from 46.8\% to 49.9\%) and LongVideoBench (from 66.9\% to 71.7\%), they are substantial when evidence is localized and videos are long: from 48.5\% to 63.5\% on LVBench, 42.1\% to 52.8\% on CG-Bench, and 62.7\% to 93.1\% on TimeScope. Remarkably, on the latter 3 benchmarks, Video PageIndex with merely 8 frames surpasses uniform sampling with 128 frames. It also consistently outperforms embedding-based frame selection~\citep{clip,aks,bolt}, adaptive keyframe sampling~\citep{aks} and Video RAG~\citep{llovi,videorag_luo,videorag_ren}.

Equally informative are our empirical findings on what does not drive these gains. Extensive ablations reveal that  augmenting the index with explicit spatial grounding, such as bounding boxes or tracking sequences from SAM 3~\citep{sam3} or the base VLM, yields no measurable gains across any configuration tested. The decisive factor is the time-stamped language index itself. Finally, we delineate the operating boundaries of our approach: for videos of only a few minutes, or tasks where evidence is globally distributed rather than temporally concentrated, standard uniform sampling remains equally competitive and avoids indexing overhead. Overall, Video PageIndex highlights
a simple design principle: structure a video once in language, and let the model decide where to spend its visual
budget before inspecting frames closely.

\section{Related Work}
\label{sec:related}

\textbf{Video Understanding with VLMs.} To process extended video inputs, one line of work focuses on expanding the visual token capacity of VLMs. This is achieved by scaling context windows~\citep{gemini15,longva,qwen25vl}, compressing visual tokens~\citep{moviechat,longvu,videochatflash}, or tiling multiple frames into composite images~\citep{videopanels}. While these techniques increase frame throughput, they  rely on uniform temporal sampling constrained by a fixed budget. Consequently, the chance of capturing brief, localized evidence decays  as video duration scales. Recent benchmarks explicitly expose this vulnerability: Video-MME v2~\citep{videomme2}, MLVU~\citep{mlvu} and LVBench~\citep{lvbench} scale evaluation to hour-long videos; CG-Bench~\citep{cgbench} annotates precise clue intervals; and TimeScope~\citep{timescope} embeds short needle segments within long videos. This work evaluates all these benchmarks.

\textbf{Query-Aware Frame Selection.} Another line of work dynamically selects frames conditioned on the input query. SeViLA~\citep{sevila} jointly trains a keyframe localizer alongside an answer generator, while Frame-Voyager~\citep{framevoyager} learns to rank multi-frame combinations. Without additional training, AKS~\citep{aks} and BOLT~\citep{bolt} balance query-visual similarity against temporal coverage, and T*~\citep{tstar} reformulates temporal search as spatial search across multi-frame grids. However, these methods typically rank candidate frames via visual embeddings using CLIP~\citep{clip} or lightweight learned scorers, discarding global video outline. In contrast, Video PageIndex evaluates structured candidate segments via  LLM reasoning.

\textbf{Agentic Video Understanding.} An alternative paradigm translates video into textual representations to exploit LLM reasoning. LLoVi~\citep{llovi} generates dense clip-level captions and aggregates them via an LLM. Agentic frameworks such as VideoAgent~\citep{videoagent_wang,videoagent_fan}, Deep Video Discovery~\citep{dvd}, and VideoARM~\citep{videoarm} interactively search across external memory banks or multi-granular databases via iterative tool use. Meanwhile, video retrieval-augmented generation (Video-RAG) methods index clips and textual metadata using embedding similarity~\citep{videorag_luo} or knowledge graphs~\citep{videorag_ren}. Closest to our work are tree-based exploration schemes: VideoTree~\citep{videotree} dynamically clusters visual embeddings and expands relevant branches; concurrently, T$^3$~\citep{t3} constructs a temporal tree via constrained clustering explored through an iterative loop; and VideoTreeSearch~\citep{videotreesearch} trains an RL agent to navigate scene trees. Video PageIndex differs in three fundamental respects:~1) its index is a question-agnostic semantic outline built once and amortized across all subsequent queries;~2) it requires no training or fine-tuning; and~3) instead of multi-turn tree traversals, it evaluates candidate segments in a single parallel step, ensuring deterministic latency and predictable compute costs.

\textbf{Hierarchical Reasoning in Text.} Our approach is conceptually grounded in hierarchical document indexing. RAPTOR~\citep{raptor} recursively clusters and summarizes text chunks into an abstracted tree; MemWalker~\citep{memwalker} navigates a tree of summaries via iterative LLM prompting; and GraphRAG~\citep{graphrag} organizes documents into hierarchical entity communities. More recently, PageIndex~\citep{pageindex} dispenses with embedding-based vector retrieval by prompting an LLM to reason directly over a document's hierarchical table of contents. Video PageIndex generalizes this paradigm to long-form multimodal video. 

\textbf{Video Structure and Temporal Grounding.} Constructing structured video representations is closely tied to video chaptering, studied at scale in VidChapters-7M~\citep{vidchapters} and explored via LLM prompting over transcripts and visual captions~\citep{chapterllama,arcchapter}. While existing chaptering benchmarks treat segment boundary identification as the primary evaluation objective, we utilize chaptering strictly as an intermediate scaffold to locate fine-grained evidence for downstream question answering. Furthermore, our formulation directly intersects with moment retrieval~\citep{qvhighlights} and grounded video QA~\citep{nextgqa,tvqaplus,cgbench}, where models must pinpoint the temporal intervals underpinning their predictions. By tracking the timestamps of the top-ranked segments, Video PageIndex naturally provides interpretable temporal attribution without auxiliary grounding heads.

\textbf{Fine-grained Spatial Evidence.} Numerous video architectures incorporate explicit object detections, bounding boxes, or tracking trajectories, either via external tool APIs~\citep{vipergpt,videoagent_fan} or retrieved textual descriptions~\citep{videorag_luo}. Recent advances in foundation models, such as SAM~2~\citep{sam2} and SAM~3~\citep{sam3}, have made high-fidelity zero-shot video tracking and open-vocabulary segmentation widely accessible. To evaluate the utility of fine-grained spatial representations, we systematically benchmarked bounding boxes and SAM~3 tracking sequences incorporated as numerical coordinates, localized image crops, or object counts. Across all variants, explicit spatial annotations do not yield consistent improvements over descriptive text; in particular, object counts derived from sparse temporal samples frequently introduced hallucinations that degraded model confidence. We highlight this empirical finding as a cautionary negative result: comprehensive semantic descriptions of temporal segments are markedly more effective than discrete, spatial coordinate annotations for long-video QA.

\section{Video PageIndex}
\label{sec:method}
Video PageIndex decouples long-video understanding into an offline content indexing phase and an online question answering phase (Figure~\ref{fig:fig_workflow_drawio}). Offline, a frozen VLM converts the video into a structured textual index of short, time-stamped segments grouped into chapters. Online, the model finds segments relevant to a question, and answers the question using visual frames sampled densely within those segments. Both stages utilize the same frozen VLM.

\begin{figure*}[t]
\centering
\includegraphics[width=1\linewidth]{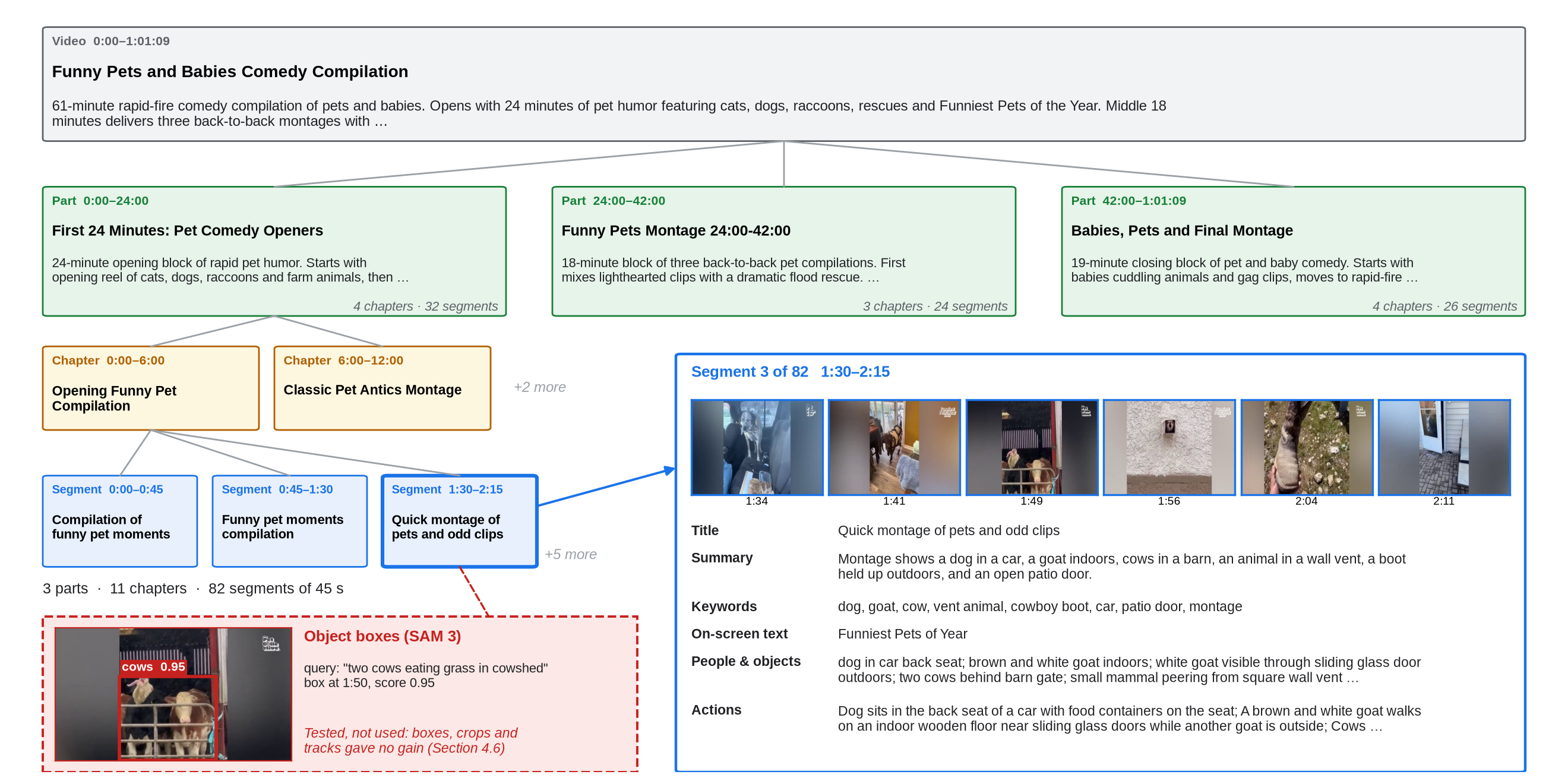}
\caption{An Example of the offline index for a video.}
\label{fig:fig_index_structure}
\end{figure*}

\subsection{Problem Setup}
\label{sec:3.1}
Given a video $V$ of duration $T$ (optionally paired with a speech transcript), a question $q$, and candidate options $\mathcal{C}$, the objective of video question answering is to model the conditional answer distribution $P(a \mid V, q, \mathcal{C})$ under a fixed visual budget of $B$ decoded frames. Standard uniform sampling conditions the VLM directly on $B$ frames spaced evenly across $[0, T]$, i.e., $P(a \mid V_{\text{unif}}, q, \mathcal{C})$, where $V_{\text{unif}}$ is independent of $q$ and increasingly likely to miss brief, localized evidence as $T$ grows.

Video PageIndex instead introduces two latent variables: a question-agnostic textual index $\mathcal{I} = (\mathcal{O}, \{d_i\}_{i=1}^{M})$ summarizing $M$ non-overlapping temporal segments and their hierarchical outline $\mathcal{O}$, and a query-dependent subset of $k$ relevant segments $\mathcal{S} \subset \{1, \dots, M\}$ ($|\mathcal{S}| = k$). The predictive distribution then factorizes as:
\begin{equation}
    P(a \mid V, q, \mathcal{C}) = \sum_{\mathcal{I}} \sum_{\mathcal{S}} \underbrace{P_{\text{ans}}(a \mid q, \mathcal{C}, \mathcal{I}, V_{\mathcal{S}})}_{\text{Online Answering}} \, \underbrace{P_{\text{sel}}(\mathcal{S} \mid q, \mathcal{I})}_{\text{Online Selection}} \, \underbrace{P_{\text{idx}}(\mathcal{I} \mid V)}_{\text{Offline Indexing}},
    \label{eq:prob_factorization}
\end{equation}
where $V_{\mathcal{S}}$ denotes $B$ frames decoded densely within the selected segments ($B/k$ frames per segment). Note that $P_{\text{idx}}(\mathcal{I} \mid V)$ is independent of the question $q$, allowing the index to be constructed once offline and amortized across all future queries.

Because exact marginalization over $\mathcal{I}$ and $\mathcal{S}$ is intractable, Video PageIndex approximates Eq.~\eqref{eq:prob_factorization} via a deterministic, training-free point-estimate pipeline instantiated by a single frozen VLM:
\begin{enumerate}
    \item \textbf{Offline Indexing:} Generate a single structured index $\hat{\mathcal{I}} \approx \arg\max_{\mathcal{I}} P_{\text{idx}}(\mathcal{I} \mid V)$ via greedy decoding (Section~\ref{sec:3.2}).
    \item \textbf{Online Selection:} Approximate $P_{\text{sel}}(\mathcal{S} \mid q, \hat{\mathcal{I}})$ by scoring each segment independently in parallel via its relevance posterior $r_i$ (Eq.~\ref{equation}) and selecting the top-$k$ subset $\hat{\mathcal{S}}$ (Section~\ref{sec:3.3}).
    \item \textbf{Online Answering:} Predict $\hat{a} = \arg\max_{a \in \mathcal{C}} P_{\text{ans}}(a \mid q, \mathcal{C}, \hat{\mathcal{I}}, V_{\hat{\mathcal{S}}})$, evaluated either directly from option-token probabilities (\emph{System-One mode}) or by introducing a latent reasoning trace $z$ (\emph{reasoning mode}, Section~\ref{sec:3.4}).
\end{enumerate}

\subsection{Offline Index Construction}
\label{sec:3.2}
To approximate $P_{\text{idx}}(\mathcal{I} \mid V)$, the offline stage converts a raw video $V$ into a question-agnostic textual index $\hat{\mathcal{I}} = (\mathcal{O}, \{d_i\}_{i=1}^{M})$ in four steps (illustrated in Figure~\ref{fig:fig_index_structure}).

\textbf{1. Temporal segmentation.} We partition $[0, T]$ into $M$ non-overlapping temporal segments $\{I_i\}_{i=1}^{M}$ using an adaptive target duration $L$:
\begin{equation}
    L = \begin{cases}
        8\text{s} & \text{if } T < 5\text{ min}, \\
        20\text{s} & \text{if } 5\text{ min} \le T \le 25\text{ min}, \\
        45\text{s} & \text{if } T > 25\text{ min}.
    \end{cases}
\end{equation}
When a speech transcript is available, each boundary snaps to the nearest sentence end within $[0.6L, 1.4L]$ of the previous boundary to preserve semantic continuity; otherwise, the video is partitioned into uniform windows of length $L$.

\textbf{2. Multimodal segment descriptions.} For each segment $I_i$, we sample 6 evenly spaced frames (resized to 448px along the longer side) and feed them alongside the segment's local transcript to the frozen VLM. The model outputs a structured metadata record $m_i$ containing six fields tailored for downstream navigation: (i) a concise title ($\le 8$ words), (ii) a distinguishing summary ($\le 30$ words), (iii) up to 8 keywords, (iv) verbatim on-screen text (OCR), (v) salient entities (people, animals, and objects described by appearance), and (vi) chronological actions.

\textbf{3. Hierarchical aggregation.} To capture global narrative structure, adjacent segments are grouped bottom-up into chapters of $c \in [2, 8]$ segments, and chapters into higher-level parts for long videos. Each parent node is assigned a synthesized title and summary ($\le 50$ words) generated solely from its child nodes. While downstream QA performs comparably with a flat segment list (Section~\ref{sec:experiments}), the hierarchy keeps the index human-interpretable and compact for ultra-long videos.

\textbf{4. Dual-view index representation.} The completed index exposes two complementary views used in the online stage:
\begin{itemize}
    \item \emph{Global outline ($\mathcal{O}$):} A time-stamped, indented textual tree of parts, chapters, and segment titles/summaries supplied to the answering stage for global context.
    \item \emph{Segment navigation texts ($\{d_i\}_{i=1}^{M}$):} A compact per-segment string combining $I_i$'s time span, parent chapter titles, summary, and keywords, used as the input to parallel relevance scoring (Section~\ref{sec:3.3}). Full metadata records $\{m_i\}$ are retained and injected only for the $k$ selected segments during answering (Section~\ref{sec:3.4}).
\end{itemize}

\subsection{Online Step 1: Parallel Segment Selection}
\label{sec:3.3}
To approximate $P_{\text{sel}}(\mathcal{S} \mid q, \hat{\mathcal{I}})$ without expensive multi-turn tree traversal, we score every segment independently in parallel using a single-step \emph{System-One} operation. Given the question $q$ and each segment's navigation text $d_i$, we prompt the frozen VLM with $(q, d_i)$, prefill the assistant response with \texttt{Answer:}, and compute the normalized next-token relevance posterior:
\begin{equation}
    r_i = \frac{p(\text{yes} \mid q, d_i)}{p(\text{yes} \mid q, d_i) + p(\text{no} \mid q, d_i)}, \quad i \in \{1, \dots, M\}.
    \label{equation}
\end{equation}
Because the question prompt prefix is identical across all $M$ calls, all single-token forward passes execute concurrently with KV prefix caching. We then form the selected subset $\hat{\mathcal{S}} \subset \{1, \dots, M\}$ by taking the top $k = 4$ highest-scoring segments and sorting them chronologically to preserve temporal order.

\subsection{Online Step 2: Answering}
\label{sec:3.4}
Conditioned on the selected windows $\hat{\mathcal{S}}$, the answering stage evaluates $P_{\text{ans}}(a \mid q, \mathcal{C}, \hat{\mathcal{I}}, V_{\hat{\mathcal{S}}})$ using a single VLM call. The prompt combines global context with localized multimodal evidence:
\begin{itemize}
    \item \textbf{Global context:} The full hierarchical outline $\mathcal{O}$ of the video.
    \item \textbf{Targeted segment evidence:} For each selected segment $i \in \hat{\mathcal{S}}$, its full metadata record $m_i$, its local speech transcript expanded by $\pm 10\text{s}$ of temporal padding, and $B/k$ frames sampled uniformly within $I_i$ ($B/k = 8$ for $B = 32, k = 4$).
\end{itemize}
The targeted frames $V_{\hat{\mathcal{S}}}$ are decoded directly from the raw video at inference time, strictly matching the uniform baseline's visual budget $B$. For multiple-choice questions, we evaluate two inference modes:
\begin{itemize}
    \item \textbf{System-One mode:} Predicts $\hat{a} = \arg\max_{a \in \mathcal{C}} P_{\text{ans}}(a \mid q, \mathcal{C}, \hat{\mathcal{I}}, V_{\hat{\mathcal{S}}})$ directly from the next-token logits of the candidate option labels.
    \item \textbf{Reasoning mode:} Generates a chain-of-thought trace $z$ (up to a 12,000-token budget at temperature $0$) before outputting $\hat{a}$, falling back to option-token logits if the token budget is exhausted.
\end{itemize}
We report results for both modes in Section~\ref{sec:experiments}.

\section{Muse-Glimmer Experiments}
\label{sec:experiments}

\subsection{Setup}
\label{sec:4.1}

All experiments in this section are conducted based on the frozen Muse-Glimmer backbone.

\textbf{Benchmarks.} We evaluate on 6 long-video question-answering benchmarks, using the full evaluation split of each (21,889 questions in total):

\begin{table}[htbp]

\centering
\small

\begin{tabular}{lrrcr}
\toprule
\textbf{Benchmark} & \textbf{Questions} & \textbf{Videos} & \textbf{Duration} & \textbf{Average} \\
\midrule
Video-MME v2~\citep{videomme2}            & 3,200  & 800   & 3.0\,min -- 35.1\,min & 10.4\,min \\
MLVU~\citep{mlvu}                  & 2,174  & 1,122 & 3.0\,min -- 9.0\,h    & 12.6\,min \\
LongVideoBench~\citep{longvideobench} & 1,337  & 753   & 8\,s -- 59.6\,min     & 7.9\,min  \\
LVBench~\citep{lvbench}                  & 1,549  & 103   & 30.1\,min -- 2.3\,h   & 67.3\,min \\
CG-Bench~\citep{cgbench}                 & 12,129 & 1,219 & 9.1\,min -- 1.8\,h    & 27.7\,min \\
TimeScope~\citep{timescope}              & 1,500  & 1,500 & 1\,min -- 3\,h        & 43.1\,min \\
\midrule
\textbf{Total}                          & \textbf{21,889} & \textbf{5,497} & \textbf{8\,s -- 9.0\,h} & --- \\
\bottomrule
\end{tabular}
\caption{Overview of video benchmark datasets, question counts, and duration statistics.}
\label{tab:benchmark_statistics}
\end{table}


Transcripts are given to the model on Video-MME v2 and LongVideoBench. The other four benchmarks are evaluated from frames only.

\textbf{Protocol.} All methods use the same backbone model and the same frame budget of B = 32 frames, except in the budget study of Section~\ref{sec:4.3}. Frames are resized to 448 pixels on the longer side. We report accuracy in both reasoning mode and System-One mode. Paired differences between methods are tested with an exact two-tailed sign test over questions.

\textbf{Baselines.} All baselines use the same frozen VLM backbone and visual budget ($B = 32$ frames):
\begin{itemize}
  \item \textit{Uniform sampling:} Feeds 32 evenly spaced frames alongside the full speech transcript (when available).
  \item \textit{Hybrid:} Appends the global Video PageIndex outline $\mathcal{O}$ to the uniform sampling prompt without performing segment selection.
  \item \textit{Query-aware frame selection:} Scores candidate frames sampled at 1~fps (capped at 1,024 frames per video) by their Qwen3-VL-Embedding-2B~\citep{qwen3vlemb} similarity to the question $q$, then selects 32 frames via two strategies: \emph{Embedding top-32}, which selects the highest-scoring frames directly, and \emph{AKS-style}, which applies a recursive split-and-judge rule following AKS~\citep{aks}, retaining a window's top frames when their scores clearly stand out, and otherwise bisecting the window and splitting its frame budget evenly.
  \item \textit{Video-RAG (caption retrieval):} Retrieves the top $k = 4$ segments from our offline index using either \emph{BM25}~\citep{bm25} or \emph{dense text retrieval} (Qwen3-VL-Embedding-2B) over the segment navigation texts $\{d_i\}$, sampling $B/k = 8$ frames per retrieved segment.
\end{itemize}

\subsection{Main Results}
\label{sec:4.2}

Table~\ref{tab:1} compares Video PageIndex with uniform sampling and the hybrid prompt. PageIndex is better than uniform sampling on every benchmark, with p $<$ 0.001 in each case, and both answer prediction mode (System-One mode and reasoning mode).  The gains are 3 to 6 points on Video-MME v2, MLVU and LongVideoBench, whose questions often ask about broad content and where uniform frames work effectively. They reach 15.0 points on LVBench and 10.7 on CG-Bench, where the evidence is a few seconds long and the videos run for an hour or more. On TimeScope the gain is 30.4 points.

The hybrid prompt, which only adds the outline, already recovers a large part of the improvement. On MLVU it matches PageIndex. On the long-video benchmarks, selecting segments and looking at them closely adds a further 5.4 points on LVBench, 5.0 on CG-Bench and 4.2 on TimeScope (p $<$ 10$^{-4}$ in each case). Direct answers with System-One operation show the same gains.

\begin{table*}[t]
\centering
\footnotesize
\begin{tabular}{lcccccc}
\toprule
Model / method & Video v2 (acc / group) & MLVU & LongVideoBench & LVBench & CG-Bench & TimeScope \\
\midrule
\multicolumn{7}{l}{\emph{Published results (settings as reported in each source)}} \\
GPT-4o~\citepnum{mlvu, longvideobench, lvbench, cgbench}  & --- & 64.6 & 66.7 & 48.9 & 45.2 & --- \\
Qwen3-VL-235B-A22B~\citepnum{videomme2} & 43.3 / 25.0 & --- & --- & --- & --- & --- \\
Qwen3.5-27B-Think~\citepnum{videomme2} & 47.6 / 29.6 & --- & --- & --- & --- & --- \\
Qwen2.5-VL-72B~\citepnum{
videomme2,qwen25vl} & 38.9 / 22.1 & 74.6 & 60.7 & 47.3 & --- & --- \\
Qwen2.5-VL-7B~\citepnum{qwen25vl,timescope} & --- & 70.2 & 56.0 & 45.3 & --- & 80.7 \\
InternVL2-78B~\citepnum{cgbench} & --- & --- & --- & --- & 42.2 & --- \\
\midrule
\multicolumn{7}{l}{\emph{Ours: 30B model, 32 frames, controlled comparison}} \\
Uniform, System-One & 39.4 / 21.1 & 64.8 (63.2) & 59.5 & 42.2 & 37.5 & 58.3 \\
Hybrid, System-One & 42.2 / 23.8 & 69.5 (68.6) & 61.8 & 50.4 & 43.1 & 86.7 \\
\textbf{Video PageIndex, System-One} & \textbf{43.2} / \textbf{24.8} & \textbf{73.0 (71.9)} & \textbf{68.4} & \textbf{56.6} & \textbf{48.4} & \textbf{90.9} \\ \hline
Uniform, reasoning & 46.8 / 29.3 & 68.7 (67.1) & 66.9 & 48.5 & 42.1 & 62.7 \\
Hybrid, reasoning & 49.0 / 31.1 & 75.1 (74.4) & 68.6 & 58.1 & 47.8 & 88.9 \\
\textbf{Video PageIndex, reasoning} & \textbf{49.9 / 32.2} & \textbf{74.6 (73.7)} & \textbf{71.7} & \textbf{63.5} & \textbf{52.8} & \textbf{93.1} \\
\bottomrule
\end{tabular}
\par\vspace{2pt}\raggedright\scriptsize
\caption{Accuracy (\%). Top: published results as reported in their sources (``---'' means not reported). Bottom: our controlled comparison with a 32-frame budget; every difference between Video PageIndex and uniform sampling is significant (p $<$ 0.001, paired sign test). }
\label{tab:1}
\end{table*}

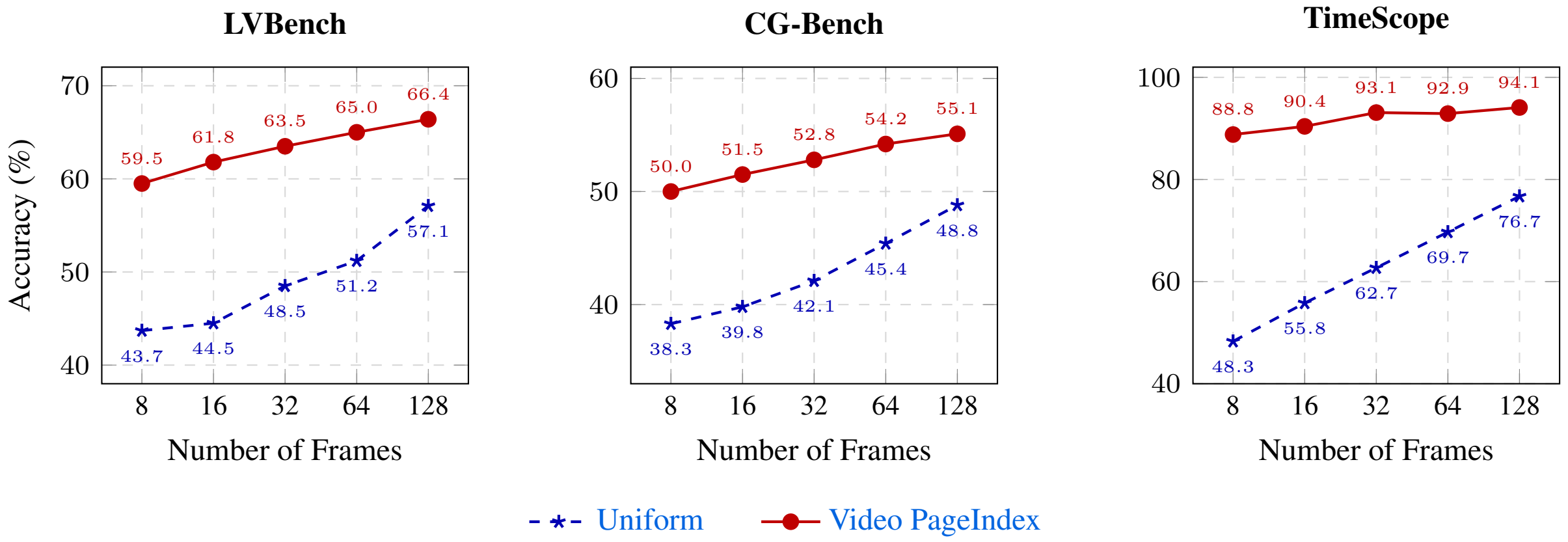
\begin{figure*}[t]
\centering

\pgfplotsset{
    frameplot/.style={
        width=\linewidth,
        height=4.8cm,
        log basis x=2,
        xtick={8,16,32,64,128},
        xticklabels={8,16,32,64,128},
        enlarge x limits=0.14, 
        xlabel={Number of Frames},
        grid=major,
        grid style={dashed, gray!30},
        tick label style={font=\footnotesize},
        label style={font=\small},
        title style={font=\small\bfseries},
        every axis plot/.append style={thick, mark size=2pt},
        nodes near coords={\pgfmathprintnumber[fixed,fixed zerofill,precision=1]{\pgfplotspointmeta}},
        nodes near coords style={font=\tiny},
    },
    uniform/.style={
        color=blue!70!black,
        mark=star,
        dashed,
        every node near coord/.append style={below, yshift=-2pt}
    },
    pageindex/.style={
        color=red!75!black,
        mark=*,
        every node near coord/.append style={above, yshift=2pt}
    }
}

\begin{subfigure}[b]{0.32\textwidth}
\centering
\begin{tikzpicture}
\begin{semilogxaxis}[
    frameplot,
    title={LVBench},
    ylabel={Accuracy (\%)},
    ymin=38, ymax=72,
    legend to name=sharedlegend,
    legend columns=2,
    legend style={draw=none, font=\small, /tikz/every even column/.append style={column sep=0.5cm}}
]
\addplot[uniform] coordinates {
    (8, 43.7) (16, 44.5) (32, 48.5) (64, 51.2) (128, 57.1)
};
\addlegendentry{Uniform}

\addplot[pageindex] coordinates {
    (8, 59.5) (16, 61.8) (32, 63.5) (64, 65.0) (128, 66.4)
};
\addlegendentry{Video PageIndex}
\end{semilogxaxis}
\end{tikzpicture}
\end{subfigure}
\hfill
\begin{subfigure}[b]{0.32\textwidth}
\centering
\begin{tikzpicture}
\begin{semilogxaxis}[
    frameplot,
    title={CG-Bench},
    ymin=33, ymax=61
]
\addplot[uniform] coordinates {
    (8, 38.3) (16, 39.8) (32, 42.1) (64, 45.4) (128, 48.8)
};
\addplot[pageindex] coordinates {
    (8, 50.0) (16, 51.5) (32, 52.8) (64, 54.2) (128, 55.1)
};
\end{semilogxaxis}
\end{tikzpicture}
\end{subfigure}
\hfill
\begin{subfigure}[b]{0.32\textwidth}
\centering
\begin{tikzpicture}
\begin{semilogxaxis}[
    frameplot,
    title={TimeScope},
    ymin=40, ymax=102
]
\addplot[uniform] coordinates {
    (8, 48.3) (16, 55.8) (32, 62.7) (64, 69.7) (128, 76.7)
};
\addplot[pageindex] coordinates {
    (8, 88.8) (16, 90.4) (32, 93.1) (64, 92.9) (128, 94.1)
};
\end{semilogxaxis}
\end{tikzpicture}
\end{subfigure}

\vspace{0.2cm}
\ref{sharedlegend}

\caption{Accuracy (\%, reasoning mode) as a function of the frame budget across LVBench, CG-Bench, and TimeScope.}
\label{fig:frame_budget}
\end{figure*}

\textbf{Comparison with published results.} The upper part of Table~\ref{tab:1} lists results published for other models. Most of these models are larger backbones, and most see more frames than our 32. The comparison is only indicative: frame counts, use of subtitles or audio, model versions and evaluation harnesses all differ between sources. The controlled comparison is the lower part of the table.
Overall, Video PageIndex lets the 30B model with 32 frames compete with much larger systems. It achieves the highest score among the listed results on
LongVideoBench (71.7, against 66.7 for GPT-4o) and
on CG-Bench (52.8, against 45.2 for GPT-4o with
128 frames).

\subsection{Frame Budget}
\label{sec:4.3}

A natural question to ask is that if uniform sampling with more frames close the gap. To answer the question, Figure~\ref{fig:frame_budget} varies the budget (B) from 8 to 128 frames on three benchmarks with short evidence in long videos. With Video PageIndex, top-k = 4 segments are kept throughout, so each segment receives B/4 frames.

As shown in the table, uniform sampling improves steadily with more frames, as the chance of hitting the evidence grows. Video PageIndex starts high and steadily improves with more frames too. \textbf{With 8 frames it is already better than uniform sampling with 128 frames} on all three benchmarks: 59.5 vs 57.1 on LVBench, 50.0 vs 48.8 on CG-Bench, and 88.8 vs 76.7 on TimeScope.

The comparison also holds when cost is measured in tokens. The outline makes a PageIndex prompt longer than a uniform prompt with the same number of frames. Even so, on LVBench PageIndex with 8 frames (22k prompt tokens) beats uniform sampling with 64 frames (21k tokens).


TimeScope also lets us vary the length of the video while keeping the type of question fixed. Uniform sampling scores 99.3 on 1-minute videos, but drops to 64.0 at 10 minutes, and 27.3 at 3 hours. Video PageIndex scores 99.3, 98.0, and 82.0 on the same buckets.

\subsection{Comparison with Frame Selection Baselines}
\label{sec:4.4}

Table~\ref{tab:3} compares Video PageIndex with smart frame-selection and caption retrieval under the same budget. Every smart frame-selection method improves over uniform sampling, which confirms that where to look matters.

Overall, Video PageIndex consistently outperform all frame-selection baselines.
 Video PageIndex is significantly better than embedding top-32, AKS-style sampler~\citep{aks} and 
also Video-RAG~\citep{videorag_luo} based on caption retrieval. The caption-retrieval  baselines use exactly the same segment descriptions as Video PageIndex, so comparing them with the ``no outline'' variant of our method isolates the effect of how segments are scored. Scoring each description with the VLM beats both BM25 and dense retrieval on all benchmarks. 

\begin{table*}[t]
\centering
\footnotesize
\begin{tabular}{lccccccc}
\toprule
Method & Video-MME v2 & MLVU & LongVideoBench & LVBench & CG-Bench & TimeScope & Avg. \\
\midrule
Uniform & 46.8 & 68.7 & 66.9 & 48.5 & 42.1 & 62.7 & 56.0 \\
Embedding top-32 & 48.5 & 73.6 & 69.2 & 58.6 & 49.2 & 91.1 & 65.0 \\
AKS-style~\citep{aks} & 49.7 & 73.2 & 68.8 & 56.0 & 47.7 & 89.5 & 64.2 \\
BM25 caption retrieval~\citep{videorag_luo} & 44.1 & 68.9 & 69.4 & 54.1 & 48.2 & 89.9 & 62.4 \\
Dense caption retrieval~\citep{videorag_luo} & 44.9 & 72.3 & 69.3 & 56.7 & 51.3 & 89.7 & 64.0 \\
Video PageIndex, no outline & 47.7 & 73.6 & 71.4 & 61.1 & 52.7 & 92.5 & 66.5 \\
Video PageIndex & \textbf{49.9} & \textbf{74.6} & \textbf{71.7} & \textbf{63.5} & \textbf{52.8} & \textbf{93.1} & \textbf{67.6} \\
\bottomrule
\end{tabular}
\caption{Accuracy (\%, reasoning mode) of selection methods under a 32-frame budget. Frame-selection baselines see 32 selected frames and the full transcript. Caption-retrieval baselines and ``no outline'' see 4 retrieved segments without the outline.}
\label{tab:3}
\end{table*}

\subsection{Does Selection Find the Evidence?}
\label{sec:4.5}

LVBench and CG-Bench annotate the time span of the evidence behind each question, so we can check the selection directly. The four segments chosen by Video PageIndex overlap the annotated span (within 5 seconds) for 67\% of LVBench questions and 65\% of CG-Bench questions. When they do, accuracy is much higher than when they do not: 70.1 vs 50.7 on LVBench, and 59.1 vs 41.4 on CG-Bench. The accuracy of uniform sampling hardly varies between the two groups of questions (48.0 vs 49.7, and 43.2 vs 40.0). This suggests that the gain comes from finding the evidence, and that the questions where selection hits are not simply easier.

\begin{figure*}[t]
\centering
\includegraphics[width=\linewidth]{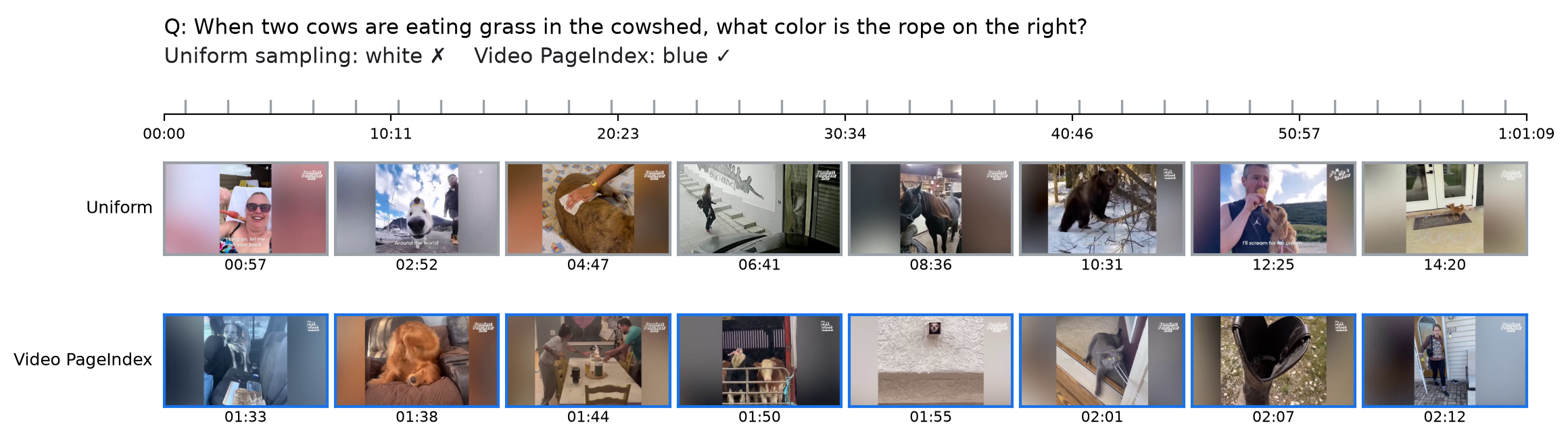}
\caption{An example where uniform sampling misses short evidence and Video PageIndex finds it. }
\label{fig:3}
\end{figure*}

Figure~\ref{fig:3} shows a typical case of evidence. The answer depends on a two-second shot in a long video, which falls between two consecutive uniform frames, so here uniform sampling never sees the cows and guesses the color. Video PageIndex gives the highest relevance score to the segment that contains the shot and samples its 8 frames inside that segment, one of which shows the cows and the rope.

\subsection{Negative Results}
\label{sec:4.6}

We document two recipes which we experimented extensively in building Video PageIndex, which however does not lead to positive results.

\begin{table*}[t]
\centering
\small
\begin{tabular}{lllccc}
\toprule
\textbf{Benchmark} & \textbf{Method} & \textbf{Mode} & \textbf{w/o SAM 3} & \textbf{w/ SAM 3} & \textbf{$p$-value} \\
\midrule
\multirow{2}{*}{\shortstack[l]{Video-MME v2 \\ (Counting)}} 
& Uniform          & Reasoning & 26.7 & 22.1 & 0.190 \\
& Video PageIndex  & Reasoning & 25.6 & 24.6 & 0.870 \\
\midrule
\multirow{2}{*}{\shortstack[l]{MLVU \\ (Counting)}} 
& Uniform          & Reasoning & 30.6 & \textbf{43.7} & 0.002 \\
& Video PageIndex  & Reasoning & \textbf{53.9} & 52.4 & 0.820 \\
\bottomrule
\end{tabular}
\caption{\textbf{SAM~3 tracking for counting tasks.} $p$-values are computed from a two-sided paired sign test.}
\label{tab:sam3_counting}
\end{table*}

\begin{table*}[t]
\centering
\small

\begin{tabular}{llccc}
\toprule
\textbf{Benchmark} & \textbf{Mode} & \textbf{32 Frames} & \textbf{28 Frames + Crops} & \textbf{$p$-value} \\
\midrule
CG-Bench (perception)  & Reasoning & \textbf{53.1} & 53.0 & 0.850 \\
LVBench (perception)       & Reasoning & \textbf{64.5} & 61.3 & 0.013 \\
\bottomrule
\end{tabular}
\caption{\textbf{SAM~3 crops for perception tasks} under a 32-image budget ($28\text{ frames} + \le 4\text{ crops}$). Subsets with $\ge 1$ crop: CG-Bench ($n=5{,}083$), LVBench ($n=612$).}
\label{tab:sam3_crops}
\end{table*}

\subsubsection{Top-down Index Search.} 

We test whether it is more effectively to identify relevant segements by top-down hierarchical search.
As summarized in Table~\ref{tab:4}, on Video-MME v2, LVBench and CG-Bench, we replace parallel scoring with root-to-leaf System-One beam search, which scores the children of the traversed nodes and keeps the best two or three, using Equation~\ref{equation}. Beam search with width 2 loses 1.6 to 2.9 points and up to 13 points of evidence recall (p $<$ 0.05). The problem is that a chapter summary often leaves out the detail a question hinges on, so the branch containing the answer gets pruned. As a result, a naive beam search with System-One regresses the results; and even a reasoning model (with CoT) that descends the tree level by level only ties with parallel System-One scoring of all segments. Besides, a reasoning model that reads the whole outline and picks four segments in one call is slightly better on Video-MME v2 (51.8 vs 49.9, p = 0.004) and on par elsewhere.
Overall, our conclusion is that scoring all leaf segments in parallel is still preferable given its efficiency advantage.

\subsubsection{Object-Level Grounding}
\label{sec:sam3_ablation}

To test whether explicit spatial grounding aids counting and fine-grained perception, we augment Video PageIndex with SAM~3~\citep{sam3} in two variants:
\begin{itemize}
    \item \textbf{Global tracking for counting:} SAM~3 tracks queried targets across 0.25--1.0\,fps video-wide frames  and appends instance counts and timestamps to the prompt. Evaluated on Video-MME v2 ($n=195$) and MLVU ($n=206$) counting tasks.
    \item \textbf{Target crops for perception:} Within the top-4 segments, SAM~3 detects queried targets (score $\ge 0.4$). Up to 4 boxes are cropped at source resolution and substituted for global frames ($28\text{ frames} + \le 4\text{ crops} = 32\text{ images}$). Evaluated on CG-Bench ($n=7{,}539$) and LVBench ($n=910$) perception tasks.
\end{itemize}

As shown in Table~\ref{tab:sam3_counting}, global tracking aids uniform sampling on MLVU ($30.6 \to 43.7$, $p=0.002$) by recovering instances missed by sparse sampling, but provides no gain over Video PageIndex ($53.9 \to 52.4$, $p=0.820$), which already isolates the target windows. On Video-MME v2, tracking lowers accuracy (up to $-7.7\%$ in direct mode, $p=0.008$), as trajectory counts struggle to segment repeated actions and sparse sampling misleads the model with undercounts. 

Table~\ref{tab:sam3_crops} shows that localized crops also fail: accuracy is unchanged on CG-Bench ($53.1$ vs.\ $53.0$) and drops by 3.2 points on LVBench ($p=0.013$, shrinking to a non-significant $-2.6$ on the subset with $\ge 1$ crop, $p=0.130$). Discarding full-frame temporal context for localized crops produces a net loss. Once candidate segments are correctly localized, errors stem from temporal reasoning rather than spatial coordinate precision; a purely textual index remains both simpler and more effective.


\begin{table}[t]
\centering
\small
\begin{tabular}{lccc}
\toprule
\textbf{Variant} & \textbf{Video-MME v2} & \textbf{LVBench} & \textbf{CG-Bench} \\
\midrule
Video PageIndex (full) & 49.9 & 63.5 & 52.8 \\
Beam search from root, width 2 & 48.3* & 60.6* & 50.4* \\
Beam search from root, width 3 & 49.0 & 61.1* & 51.5* \\
Reasoning model descends the tree & 50.5 & 65.1 & 53.2 \\
Reasoning model picks from full outline & 51.8* & 65.1 & 53.1 \\
\bottomrule
\end{tabular}
\caption{Ablations (accuracy \%, reasoning mode). * marks a significant difference from the full method (p $<$ 0.05).}
\label{tab:4}
\vspace{-4mm}
\end{table}

\begin{table}[ht]
\centering
\small
\begin{tabular}{lcccc}
\toprule
Slice & Questions & Baseline & PageIndex & $\Delta$ \\
\midrule
\multicolumn{5}{l}{\emph{Video length}} \\
under 1 minute & 341 & 78.6 & 80.4 & +1.8 \\
1--3 minutes & 321 & 95.3 & 96.3 & +0.9 \\
3--10 minutes & 4,187 & 60.3 & 63.9 & +3.5* \\
10--30 minutes & 10,027 & 46.2 & 56.7 & +10.5* \\
30--60 minutes & 5,460 & 41.8 & 54.6 & +12.7* \\
over 60 minutes & 1,553 & 42.6 & 67.1 & +24.5* \\
\midrule
\multicolumn{5}{l}{\emph{Question type}} \\
MLVU anomaly recognition & 200 & 73.0 & 71.0 & $-$2.0 \\
MLVU topic reasoning & 263 & 88.2 & 87.5 & $-$0.8 \\
Video-MME v2 logic groups & 1,124 & 54.7 & 55.0 & +0.3 \\
Video-MME v2 causal reasoning & 150 & 59.3 & 49.3 & $-$10.0* \\
MLVU counting & 206 & 30.6 & 53.9 & +23.3* \\
TimeScope temporal & 500 & 56.4 & 89.8 & +33.4* \\
\bottomrule
\end{tabular}
\caption{Accuracy (\%, under reasoning mode) of baseline VLM uniform sampling and Video PageIndex on subsets of the six benchmarks.}
\label{tab:5}
\end{table}

\subsection{When Video PageIndex Help Less?}
\label{sec:4.7}

Video PageIndex does not help every question equally. To see when encoding the whole video with uniformly sampled frames is just as good, we split the 21,889 questions of the six benchmarks by properties of the video and the question, and compare the two methods on the same questions. As shown in Table~\ref{tab:5}, there are following cases where Video PageIndex does not show significant gains.

\textbf{Short videos.} The gain grows with the length of the video, from +0.9 to +1.8 points (not significant) below 3 minutes, to +3.5 for 3--10 minutes and +24.5 above an hour. For a video of a few minutes, 32 uniform frames are already a few seconds apart, so there is little left to find.



\textbf{Holistic and causal questions.} Questions about  the video as a whole show no gain: MLVU anomaly recognition ($-$2.0), MLVU topic reasoning ($-$0.8), and the logic groups of Video-MME v2 (+0.3). Causal-reasoning questions in Video-MME v2 even favor uniform sampling ($-$10.0, p = 0.02), because they connect events that the four selected segments may not jointly cover. Counting and temporal questions, by contrast, gain the most (+23.3 and +33.4).



\subsection{Cost}
\label{sec:4.8}

We measured token usage exactly on a sample of 40 videos per benchmark. Building the index costs 1.7 to 4.6 model calls, 1.8--4.9k prompt tokens and 2.6--7.0k completion tokens per minute of video, so an hour-long video takes about 260k tokens. This cost is paid once per video and shared by every question about it.

At question time, selection takes one scoring call per segment: 27 to 80 calls per question (which can be batched) on our benchmarks, with 8k to 18k prompt tokens that are largely served from the prefix cache, and one generated token each in the System-One operation. The answer call reads 19k to 28k prompt tokens, against 11k to 16k for uniform sampling, because the prompt includes the outline. It generates fewer reasoning tokens than uniform sampling: 0.6k to 3.0k, against 2.1k to 3.7k.

Finally, the System-One and reasoning modes can also be combined: answering in System-One mode whenever its answer is confident (top probability $\geq$ 0.8), and reasoning otherwise, skips reasoning on 30\% to 82\% of questions at a cost of at most 0.7 points in the eval benchmarks.
\section{Qwen Experiment}
\label{sec:supp_backbone_scaling}

We conduct further experiments using Qwen 3.5 backbones. In the following experiments, we systematically evaluate cross-scale pairings of the offline indexer and the online question answerer backbones (all based on Qwen 3.5) to quantify how parameter scaling affects each stage independently.

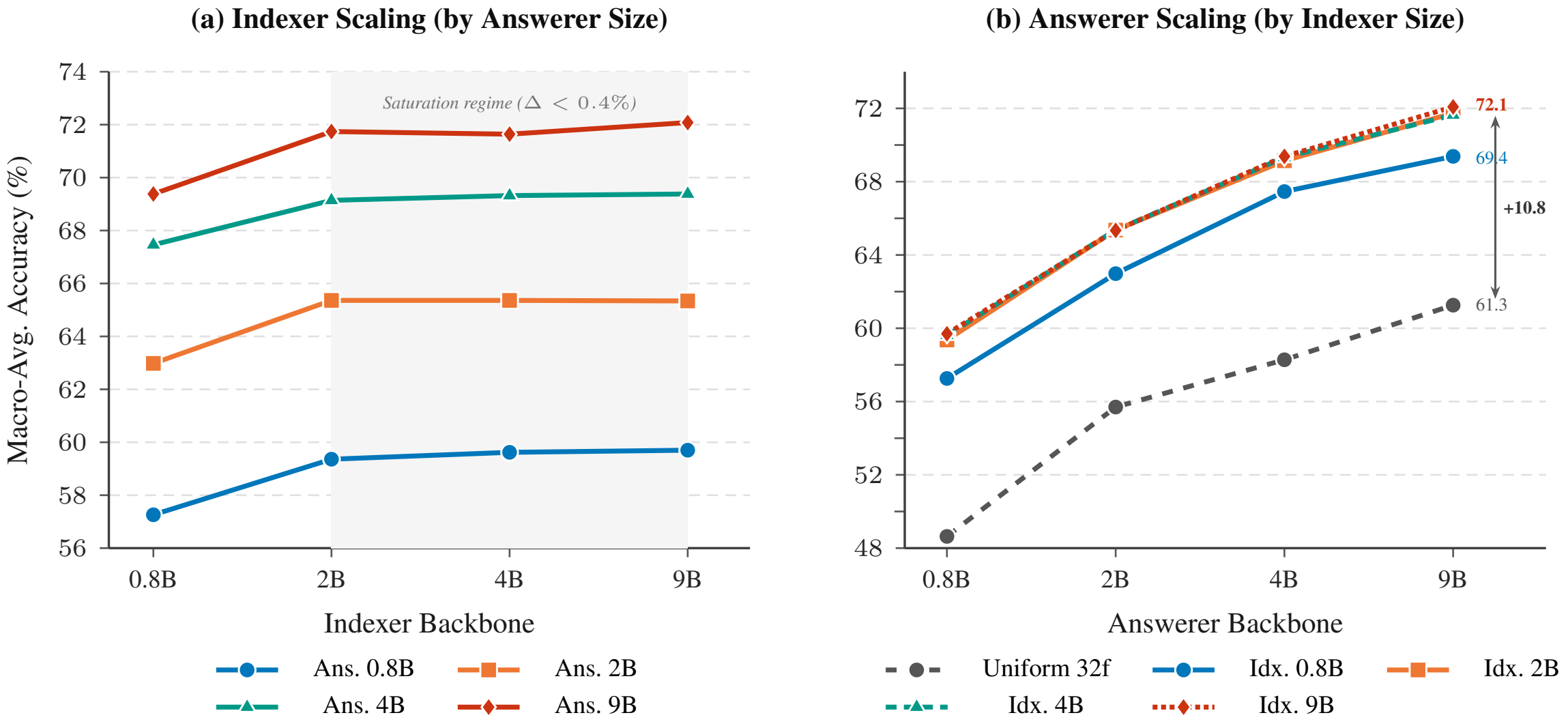
\begin{figure*}[t]
\centering
\begin{tikzpicture}
  \definecolor{acadBlue}{HTML}{0077BB}   
  \definecolor{acadAmber}{HTML}{EE7733}  
  \definecolor{acadTeal}{HTML}{009988}   
  \definecolor{acadRed}{HTML}{CC3311}    
  \definecolor{acadGray}{HTML}{555555}   

  \begin{groupplot}[
    group style={
      group size=2 by 1,
      horizontal sep=1.5cm,
      ylabels at=edge left,
    },
    width=0.47\textwidth,
    height=6.2cm,
    axis x line*=bottom,
    axis y line*=left,
    axis line style={draw=black!75, line width=0.65pt},
    tick align=outside,
    tick style={draw=black!65, line width=0.5pt},
    major tick length=2.5pt,
    ymajorgrids=true,
    major grid style={densely dashed, black!12, line width=0.5pt},
    tick label style={font=\scriptsize, text=black!85},
    label style={font=\footnotesize, text=black!90},
    title style={font=\footnotesize\bfseries, text=black!95, yshift=1pt},
    legend style={
      font=\scriptsize,
      draw=none,
      fill=none,
      at={(0.5,-0.20)},
      anchor=north,
      column sep=7pt,
      /tikz/every even column/.append style={column sep=9pt},
    },
    every axis plot/.append style={
      line width=1.35pt,
      mark size=2.3pt,
      mark options={draw=white, line width=0.55pt},
    },
  ]

  \nextgroupplot[
    title={(a) Indexer Scaling (by Answerer Size)},
    xlabel={Indexer Backbone},
    ylabel={Macro-Avg.\ Accuracy (\%)},
    xtick={0,1,2,3},
    xticklabels={0.8B, 2B, 4B, 9B},
    xmin=-0.25, xmax=3.35,
    ymin=56, ymax=74,
    ytick={56,58,60,62,64,66,68,70,72,74},
    legend columns=2,
  ]
    \fill[black!4] (axis cs:1,56) rectangle (axis cs:3,74);
    \node[font=\tiny\itshape, text=black!55, anchor=north] at (axis cs:2,73.6)
      {Saturation regime ($\Delta < 0.4\%$)};

    \addplot[color=acadBlue, mark=*] coordinates {
      (0,57.26) (1,59.36) (2,59.62) (3,59.70)
    };
    \addlegendentry{Ans.\ 0.8B}

    \addplot[color=acadAmber, mark=square*] coordinates {
      (0,62.98) (1,65.36) (2,65.36) (3,65.34)
    };
    \addlegendentry{Ans.\ 2B}

    \addplot[color=acadTeal, mark=triangle*, mark options={draw=white, line width=0.55pt, scale=1.15}] coordinates {
      (0,67.46) (1,69.14) (2,69.32) (3,69.38)
    };
    \addlegendentry{Ans.\ 4B}

    \addplot[color=acadRed, mark=diamond*, mark options={draw=white, line width=0.55pt, scale=1.15}] coordinates {
      (0,69.38) (1,71.74) (2,71.64) (3,72.08)
    };
    \addlegendentry{Ans.\ 9B}

  \nextgroupplot[
    title={(b) Answerer Scaling (by Indexer Size)},
    xlabel={Answerer Backbone},
    xtick={0,1,2,3},
    xticklabels={0.8B, 2B, 4B, 9B},
    xmin=-0.25, xmax=3.55,
    ymin=48, ymax=74,
    ytick={48,52,56,60,64,68,72},
    minor y tick num=1,
    legend columns=3,
  ]
    \addplot[color=acadGray, dashed, mark=*, mark options={solid, draw=white, line width=0.55pt}] coordinates {
      (0,48.64) (1,55.70) (2,58.28) (3,61.26)
    };
    \addlegendentry{Uniform 32f}

    \addplot[color=acadBlue, mark=*] coordinates {
      (0,57.26) (1,62.98) (2,67.46) (3,69.38)
    };
    \addlegendentry{Idx.\ 0.8B}

    \addplot[color=acadAmber, mark=square*] coordinates {
      (0,59.36) (1,65.36) (2,69.14) (3,71.74)
    };
    \addlegendentry{Idx.\ 2B}

    \addplot[color=acadTeal, densely dashed, mark=triangle*, mark options={solid, draw=white, line width=0.55pt, scale=1.15}] coordinates {
      (0,59.62) (1,65.36) (2,69.32) (3,71.64)
    };
    \addlegendentry{Idx.\ 4B}

    \addplot[color=acadRed, densely dotted, mark=diamond*, mark options={solid, draw=white, line width=0.55pt, scale=1.15}] coordinates {
      (0,59.70) (1,65.34) (2,69.38) (3,72.08)
    };
    \addlegendentry{Idx.\ 9B}

    \node[font=\tiny\bfseries, text=acadRed, anchor=west]  at (axis cs:3.06,72.2) {72.1};
    \node[font=\tiny, text=acadBlue, anchor=west]          at (axis cs:3.06,69.3) {69.4};
    \node[font=\tiny, text=acadGray, anchor=west]          at (axis cs:3.06,61.3) {61.3};

    \draw[{Stealth[length=3.5pt]}-{Stealth[length=3.5pt]}, black!65, line width=0.6pt]
      (axis cs:3.25,61.6) -- (axis cs:3.25,71.6)
      node[midway, right, font=\tiny\bfseries, text=black!80, inner sep=2pt] {+10.8};

  \end{groupplot}
\end{tikzpicture}
\caption{\textbf{Asymmetric scaling of Qwen3.5 indexer and answerer backbones (5-benchmark macro-average).}
(a) Scaling the PageIndex backbone saturates at 2B across all answerer sizes ($\Delta < 0.4\%$ from 2B to 9B).
(b) Scaling the answerer backbone continues to yield steady gains up to 9B, with PageIndex outperforming Uniform 32-frame sampling by up to $+10.8\%$ macro-average accuracy.}
\label{fig:indexer_answerer_scaling}
\end{figure*}

\begin{table*}[ht]
\centering
\scriptsize
\setlength{\tabcolsep}{4.5pt}
\renewcommand{\arraystretch}{1.12}

\begin{tabular}{llcccc}
\toprule
\textbf{Benchmark (videos / questions)} & \textbf{Indexer / Answerer} & \textbf{Qwen3.5-0.8B} & \textbf{Qwen3.5-2B} & \textbf{Qwen3.5-4B} & \textbf{Qwen3.5-9B} \\
\midrule
\multirow{5}{*}{\makecell[l]{\textbf{TimeScope}}}
 & Uniform 32 frames & 49.9 & 59.9 & 57.3 & 60.8 \\
 & PageIndex, 0.8B index & 78.1 & 82.9 & 85.8 & 85.1 \\
 & PageIndex, 2B index & 82.3 & 86.1 & 89.1 & 88.9 \\
 & PageIndex, 4B index & 82.8 & 85.5 & 88.5 & 89.5 \\
 & PageIndex, 9B index & 82.2 & 86.2 & 89.1 & 89.3 \\
\midrule
\multirow{5}{*}{\makecell[l]{\textbf{LVBench}}}
 & Uniform 32 frames  & 35.2 & 39.1 & 43.0 & 44.9 \\
 & PageIndex, 0.8B index & 43.7 & 47.9 & 52.7 & 54.9 \\
 & PageIndex, 2B index & 45.7 & 50.6 & 56.6 & 58.0 \\
 & PageIndex, 4B index & 46.2 & 50.8 & 55.3 & 58.3 \\
 & PageIndex, 9B index & 48.2 & 51.2 & 57.0 & 58.4 \\
\midrule
\multirow{5}{*}{\makecell[l]{\textbf{MLVU}}}
 & Uniform 32 frames & 58.0 & 66.7 & 69.7 & 71.3 \\
 & PageIndex, 0.8B index & 59.1 & 66.1 & 70.9 & 73.6 \\
 & PageIndex, 2B index & 61.8 & 68.9 & 72.3 & 75.3 \\
 & PageIndex, 4B index & 63.2 & 69.8 & 73.3 & 75.8 \\
 & PageIndex, 9B index & 62.0 & 69.8 & 71.9 & 76.1 \\
\midrule
\multirow{5}{*}{\makecell[l]{\textbf{LongVideoBench}\\+transcript}}
 & Uniform 32 frames + full transcript & 51.5 & 57.7 & 61.7 & 65.4 \\
 & PageIndex, 0.8B index & 54.4 & 60.3 & 66.0 & 68.1 \\
 & PageIndex, 2B index & 54.6 & 62.1 & 65.3 & 69.8 \\
 & PageIndex, 4B index & 54.2 & 62.3 & 65.6 & 68.5 \\
 & PageIndex, 9B index & 54.2 & 61.6 & 66.4 & 70.0 \\
\midrule
\multirow{5}{*}{\makecell[l]{\textbf{LongVideoBench}\\no transcript}}
 & Uniform 32 frames & 48.6 & 55.1 & 59.7 & 63.9 \\
 & PageIndex, 0.8B index & 51.0 & 57.7 & 61.9 & 65.2 \\
 & PageIndex, 2B index & 52.4 & 59.1 & 62.4 & 66.7 \\
 & PageIndex, 4B index & 51.7 & 58.4 & 63.9 & 66.1 \\
 & PageIndex, 9B index & 51.9 & 57.9 & 62.5 & 66.6 \\

\bottomrule
\end{tabular}
\caption{\textbf{Cross-scale evaluation of Qwen3.5 indexer and answerer backbones across  long-video benchmarks.}}
\label{tab:supp_indexer_answerer_scaling}
\end{table*}

\paragraph{Model Grid and Benchmarks.}
We instantiate both the offline indexer and the online question answerer using the Qwen3.5 across four parameter scales: \textbf{0.8B}, \textbf{2B}, \textbf{4B}, and \textbf{9B}, forming a complete $4 \times 4$ cross-scale matrix (16 configurations per evaluation split). We evaluate all configurations on full validation/test splits across the following long-video understanding benchmarks: TimeScope, LVBench, MLVU and LongVideoBench (both with and without ASR transcripts).

Table~\ref{tab:supp_indexer_answerer_scaling}  presents the full cross-scale matrix alongside the uniform 32-frame baseline. Video PageIndex outperforms the baseline in 79 of the 80 cells; the exception is MLVU with a 0.8B index and a 2B answerer (66.1 vs 66.7). Averaged over the four benchmark columns without transcripts, scaling up the answerer from 0.8B to 9B raises accuracy by +11.4 to +11.7 points for every index and by +12.3 for uniform sampling, so the gain from the index is roughly constant across answerer sizes rather than growing with them. Scaling up the indexer from 0.8B to 9B adds +2.3 to +3.1 points on the same columns, and almost all of it comes from moving from 0.8B to 2B: a 2B index is within about half a point of a 9B index for every answerer, so a small model suffices to build the index. Figure~\ref{fig:indexer_answerer_scaling} shows the scaling of Qwen3.5 indexer vs. answerer backbones using the 5-benchmark macro-average. As is shown in the figure, scaling the indexer backbone saturates around 2B across all answerer sizes, while scaling the answerer backbone continues to yield
steady gains, with Video PageIndex consistently outperforming the uniform 32-frame baseline.
\section{Conclusion}
\label{sec:conclusion}

In this work, we explored a simple premise: video understanding improves  when a vision-language model decides where to look before looking closely. We propose Video PageIndex, which constructs an offline textual index once per video, enabling the downstream VLM at inference time to rank segment descriptions and concentrate its  frame budget on the  critical intervals. Across 6 long-video benchmarks, Video PageIndex consistently outperforms vanilla VLM. On LVBench, CG-Bench and TimeScope, 8 targeted frames outperform 128 uniformly spaced ones. 
Our ablations isolate the primary drivers of these gains: effective frame selection relies on high-quality, time-stamped index descriptions; scoring them with the VLM helps most on long videos with brief evidence. Complex structural overhead—such as hierarchical top-down search , or dense bounding-box trajectories—provides negligible benefit. These findings suggest a simple design principle to improve video understanding with a fully textual outline.

\bibliographystyle{assets/plainnat}
\bibliography{references}

\begin{thebibliography}{47}
\providecommand{\natexlab}[1]{#1}
\providecommand{\url}[1]{\texttt{#1}}
\expandafter\ifx\csname urlstyle\endcsname\relax
  \providecommand{\doi}[1]{doi: #1}\else
  \providecommand{\doi}{doi: \begingroup \urlstyle{rm}\Url}\fi

\bibitem[Bai et~al.(2025)Bai, Chen, Liu, Wang, Ge, Song, Dang, Wang, Wang,
  Tang, Zhong, Zhu, Yang, Li, Wan, Wang, Ding, Fu, Xu, Ye, Zhang, Xie, Cheng,
  Zhang, Yang, Xu, and Lin]{qwen25vl}
Shuai Bai, Keqin Chen, Xuejing Liu, Jialin Wang, Wenbin Ge, Sibo Song, Kai
  Dang, Peng Wang, Shijie Wang, Jun Tang, Humen Zhong, Yuanzhi Zhu, Mingkun
  Yang, Zhaohai Li, Jianqiang Wan, Pengfei Wang, Wei Ding, Zheren Fu, Yiheng
  Xu, Jiabo Ye, Xi~Zhang, Tianbao Xie, Zesen Cheng, Hang Zhang, Zhibo Yang,
  Haiyang Xu, and Junyang Lin.
\newblock {Qwen2.5-VL} technical report.
\newblock \emph{arXiv preprint arXiv:2502.13923}, 2025.

\bibitem[Carion et~al.(2026)Carion, Gustafson, Hu, Debnath, Hu, Suris, Ryali,
  Alwala, Khedr, Huang, Lei, Ma, Guo, Kalla, Marks, Greer, Wang, Sun,
  R{\"a}dle, Afouras, Mavroudi, Xu, Wu, Zhou, Momeni, Hazra, Ding, Vaze,
  Porcher, Li, Li, Kamath, Cheng, Doll{\'a}r, Ravi, Saenko, Zhang, and
  Feichtenhofer]{sam3}
Nicolas Carion, Laura Gustafson, Yuan-Ting Hu, Shoubhik Debnath, Ronghang Hu,
  Didac Suris, Chaitanya Ryali, Kalyan~Vasudev Alwala, Haitham Khedr, Andrew
  Huang, Jie Lei, Tengyu Ma, Baishan Guo, Arpit Kalla, Markus Marks, Joseph
  Greer, Meng Wang, Peize Sun, Roman R{\"a}dle, Triantafyllos Afouras,
  Effrosyni Mavroudi, Katherine Xu, Tsung-Han Wu, Yu~Zhou, Liliane Momeni,
  Rishi Hazra, Shuangrui Ding, Sagar Vaze, Francois Porcher, Feng Li, Siyuan
  Li, Aishwarya Kamath, Ho~Kei Cheng, Piotr Doll{\'a}r, Nikhila Ravi, Kate
  Saenko, Pengchuan Zhang, and Christoph Feichtenhofer.
\newblock {SAM} 3: Segment anything with concepts.
\newblock In \emph{International Conference on Learning Representations
  (ICLR)}, 2026.

\bibitem[Chen et~al.(2025)Chen, Liu, Huang, He, Pei, Xu, Wang, Lu, and
  Wang]{cgbench}
Guo Chen, Yicheng Liu, Yifei Huang, Yuping He, Baoqi Pei, Jilan Xu, Yali Wang,
  Tong Lu, and Limin Wang.
\newblock {CG-Bench}: Clue-grounded question answering benchmark for long video
  understanding.
\newblock In \emph{International Conference on Learning Representations
  (ICLR)}, 2025.

\bibitem[Chen et~al.(2023)Chen, Pasunuru, Weston, and Celikyilmaz]{memwalker}
Howard Chen, Ramakanth Pasunuru, Jason Weston, and Asli Celikyilmaz.
\newblock Walking down the memory maze: Beyond context limit through
  interactive reading.
\newblock \emph{arXiv:2310.05029}, 2023.

\bibitem[Doorenbos et~al.(2026)Doorenbos, Spurio, and Gall]{videopanels}
Lars Doorenbos, Federico Spurio, and Juergen Gall.
\newblock Video panels for long video understanding.
\newblock In \emph{Proceedings of the IEEE/CVF Conference on Computer Vision
  and Pattern Recognition (CVPR)}, 2026.

\bibitem[Ebrahim~Abtahizadeh et~al.(2026)Ebrahim~Abtahizadeh, Aghamelu, Ahmed,
  Acuna, Audran-Reiss, Avrahamy, Bachrach, Balioglu, Budhiraja, {\c{C}}elebi,
  et~al.]{ebrahim2026muse}
Arash Ebrahim~Abtahizadeh, Muna Aghamelu, Adil Ahmed, Juan~C Acuna, Alexis
  Audran-Reiss, Asaf Avrahamy, Yoram Bachrach, Can Balioglu, Amar Budhiraja,
  Onur {\c{C}}elebi, et~al.
\newblock Muse glimmer 30b: An on-device agentic model.
\newblock \emph{arXiv e-prints}, pages arXiv--2610, 2026.

\bibitem[Edge et~al.(2024)Edge, Trinh, Cheng, Bradley, Chao, Mody, Truitt,
  Metropolitansky, Ness, and Larson]{graphrag}
Darren Edge, Ha~Trinh, Newman Cheng, Joshua Bradley, Alex Chao, Apurva Mody,
  Steven Truitt, Dasha Metropolitansky, Robert~Osazuwa Ness, and Jonathan
  Larson.
\newblock From local to global: A graph {RAG} approach to query-focused
  summarization.
\newblock \emph{arXiv:2404.16130}, 2024.

\bibitem[Fan et~al.(2024)Fan, Ma, Wu, Du, Li, Gao, and Li]{videoagent_fan}
Yue Fan, Xiaojian Ma, Rujie Wu, Yuntao Du, Jiaqi Li, Zhi Gao, and Qing Li.
\newblock {VideoAgent}: A memory-augmented multimodal agent for video
  understanding.
\newblock In \emph{Proceedings of the European Conference on Computer Vision
  (ECCV)}, Lecture Notes in Computer Science, pages 75--92. Springer, 2024.

\bibitem[Fu et~al.(2026)Fu, Yuan, Dong, Zhang, Shen, Hu, Li, Su, Long, Xie,
  Xie, Zheng, Yang, Cao, Wu, Liu, Sun, Shan, and He]{videomme2}
Chaoyou Fu, Haozhi Yuan, Yuhao Dong, Yi-Fan Zhang, Yunhang Shen, Xiaoxing Hu,
  Xueying Li, Jinsen Su, Chengwu Long, Xiaoyao Xie, Yongkang Xie, Xiawu Zheng,
  Xue Yang, Haoyu Cao, Yunsheng Wu, Ziwei Liu, Xing Sun, Caifeng Shan, and Ran
  He.
\newblock {Video-MME-v2}: Towards the next stage in benchmarks for
  comprehensive video understanding.
\newblock \emph{arXiv preprint arXiv:2604.05015}, 2026.

\bibitem[{Gemini Team}(2024)]{gemini15}
{Gemini Team}.
\newblock Gemini 1.5: Unlocking multimodal understanding across millions of
  tokens of context.
\newblock \emph{arXiv preprint arXiv:2403.05530}, 2024.

\bibitem[Huang and Satoh(2026)]{t3}
Ziling Huang and Shin'ichi Satoh.
\newblock Temporal tree of thought: Reasoning-guided visual cue search for
  long-video understanding.
\newblock In \emph{Findings of the Association for Computational Linguistics:
  EMNLP 2026}, pages 13233--13251, 2026.

\bibitem[Kahneman et~al.(2011)Kahneman, Egan, et~al.]{kahneman2011thinking}
Daniel Kahneman, Patrick Egan, et~al.
\newblock \emph{Thinking, fast and slow}, volume~1.
\newblock Farrar, straus and Giroux, New York, 2011.

\bibitem[Lei et~al.(2020)Lei, Yu, Berg, and Bansal]{tvqaplus}
Jie Lei, Licheng Yu, Tamara~L. Berg, and Mohit Bansal.
\newblock {TVQA+}: Spatio-temporal grounding for video question answering.
\newblock In \emph{Proceedings of the 58th Annual Meeting of the Association
  for Computational Linguistics (ACL)}, pages 8211--8225, 2020.

\bibitem[Lei et~al.(2021)Lei, Berg, and Bansal]{qvhighlights}
Jie Lei, Tamara~L. Berg, and Mohit Bansal.
\newblock {QVHighlights}: Detecting moments and highlights in videos via
  natural language queries.
\newblock In \emph{Advances in Neural Information Processing Systems
  (NeurIPS)}, 2021.

\bibitem[Li et~al.(2026{\natexlab{a}})Li, Zhang, Long, Chen, Song, Bai, Yang,
  Xie, Yang, Liu, Zhou, and Lin]{qwen3vlemb}
Mingxin Li, Yanzhao Zhang, Dingkun Long, Keqin Chen, Sibo Song, Shuai Bai,
  Zhibo Yang, Pengjun Xie, An~Yang, Dayiheng Liu, Jingren Zhou, and Junyang
  Lin.
\newblock {Qwen3-VL-Embedding} and {Qwen3-VL-Reranker}: A unified framework for
  state-of-the-art multimodal retrieval and ranking.
\newblock \emph{arXiv:2601.04720}, 2026{\natexlab{a}}.

\bibitem[Li et~al.(2026{\natexlab{b}})Li, Wang, Yu, Zeng, Zhu, Huang, Gao, Li,
  He, Wang, Qiao, Wang, and Wang]{videochatflash}
Xinhao Li, Yi~Wang, Jiashuo Yu, Xiangyu Zeng, Yuhan Zhu, Haian Huang, Jianfei
  Gao, Kunchang Li, Yinan He, Chenting Wang, Yu~Qiao, Yali Wang, and Limin
  Wang.
\newblock {VideoChat-Flash}: Hierarchical compression for long-context video
  modeling.
\newblock In \emph{International Conference on Learning Representations
  (ICLR)}, 2026{\natexlab{b}}.

\bibitem[Liu et~al.(2025)Liu, Zhao, Xu, and Ghanem]{bolt}
Shuming Liu, Chen Zhao, Tianqi Xu, and Bernard Ghanem.
\newblock {BOLT}: Boost large vision-language model without training for
  long-form video understanding.
\newblock In \emph{Proceedings of the IEEE/CVF Conference on Computer Vision
  and Pattern Recognition (CVPR)}, pages 3318--3327, 2025.

\bibitem[Luo et~al.(2025)Luo, Zheng, Li, Yin, Lin, Fu, Huang, Ji, Chao, Luo,
  and Ji]{videorag_luo}
Yongdong Luo, Xiawu Zheng, Guilin Li, Shukang Yin, Haojia Lin, Chaoyou Fu,
  Jinfa Huang, Jiayi Ji, Fei Chao, Jiebo Luo, and Rongrong Ji.
\newblock {Video-RAG}: Visually-aligned retrieval-augmented long video
  comprehension.
\newblock In \emph{Advances in Neural Information Processing Systems
  (NeurIPS)}, 2025.

\bibitem[Pu et~al.(2025)Pu, Wang, Ge, Ge, Li, and Shan]{arcchapter}
Junfu Pu, Teng Wang, Yixiao Ge, Yuying Ge, Chen Li, and Ying Shan.
\newblock {ARC-Chapter}: Structuring hour-long videos into navigable chapters
  and hierarchical summaries.
\newblock \emph{arXiv:2511.14349}, 2025.

\bibitem[Radford et~al.(2021)Radford, Kim, Hallacy, Ramesh, Goh, Agarwal,
  Sastry, Askell, Mishkin, Clark, Krueger, and Sutskever]{clip}
Alec Radford, Jong~Wook Kim, Chris Hallacy, Aditya Ramesh, Gabriel Goh,
  Sandhini Agarwal, Girish Sastry, Amanda Askell, Pamela Mishkin, Jack Clark,
  Gretchen Krueger, and Ilya Sutskever.
\newblock Learning transferable visual models from natural language
  supervision.
\newblock In \emph{Proceedings of the International Conference on Machine
  Learning (ICML)}, volume 139 of \emph{Proceedings of Machine Learning
  Research}, 2021.

\bibitem[Ravi et~al.(2025)Ravi, Gabeur, Hu, Hu, Ryali, Ma, Khedr, R{\"a}dle,
  Rolland, Gustafson, Mintun, Pan, Alwala, Carion, Wu, Girshick, Doll{\'a}r,
  and Feichtenhofer]{sam2}
Nikhila Ravi, Valentin Gabeur, Yuan-Ting Hu, Ronghang Hu, Chaitanya Ryali,
  Tengyu Ma, Haitham Khedr, Roman R{\"a}dle, Chloe Rolland, Laura Gustafson,
  Eric Mintun, Junting Pan, Kalyan~Vasudev Alwala, Nicolas Carion, Chao-Yuan
  Wu, Ross Girshick, Piotr Doll{\'a}r, and Christoph Feichtenhofer.
\newblock {SAM} 2: Segment anything in images and videos.
\newblock In \emph{International Conference on Learning Representations
  (ICLR)}, 2025.

\bibitem[Ren et~al.(2025)Ren, Xu, Xia, Wang, Yin, and Huang]{videorag_ren}
Xubin Ren, Lingrui Xu, Long Xia, Shuaiqiang Wang, Dawei Yin, and Chao Huang.
\newblock {VideoRAG}: Retrieval-augmented generation with extreme long-context
  videos.
\newblock \emph{arXiv:2502.01549}, 2025.

\bibitem[Robertson and Zaragoza(2009)]{bm25}
Stephen Robertson and Hugo Zaragoza.
\newblock The probabilistic relevance framework: {BM25} and beyond.
\newblock \emph{Foundations and Trends in Information Retrieval}, 3\penalty0
  (4):\penalty0 333--389, 2009.

\bibitem[Sarthi et~al.(2024)Sarthi, Abdullah, Tuli, Khanna, Goldie, and
  Manning]{raptor}
Parth Sarthi, Salman Abdullah, Aditi Tuli, Shubh Khanna, Anna Goldie, and
  Christopher~D. Manning.
\newblock {RAPTOR}: Recursive abstractive processing for tree-organized
  retrieval.
\newblock In \emph{International Conference on Learning Representations
  (ICLR)}, 2024.

\bibitem[Shen et~al.(2025)Shen, Xiong, Zhao, Wu, Chen, Zhu, Liu, Xiao,
  Varadarajan, Bordes, Liu, Xu, Kim, Soran, Krishnamoorthi, Elhoseiny, and
  Chandra]{longvu}
Xiaoqian Shen, Yunyang Xiong, Changsheng Zhao, Lemeng Wu, Jun Chen, Chenchen
  Zhu, Zechun Liu, Fanyi Xiao, Balakrishnan Varadarajan, Florian Bordes, Zhuang
  Liu, Hu~Xu, Hyunwoo~J. Kim, Bilge Soran, Raghuraman Krishnamoorthi, Mohamed
  Elhoseiny, and Vikas Chandra.
\newblock {LongVU}: Spatiotemporal adaptive compression for long video-language
  understanding.
\newblock In \emph{Proceedings of the International Conference on Machine
  Learning (ICML)}, volume 267 of \emph{Proceedings of Machine Learning
  Research}, 2025.

\bibitem[Song et~al.(2024)Song, Chai, Wang, Zhang, Zhou, Wu, Chi, Guo, Ye,
  Zhang, Lu, Hwang, and Wang]{moviechat}
Enxin Song, Wenhao Chai, Guanhong Wang, Yucheng Zhang, Haoyang Zhou, Feiyang
  Wu, Haozhe Chi, Xun Guo, Tian Ye, Yanting Zhang, Yan Lu, Jenq-Neng Hwang, and
  Gaoang Wang.
\newblock {MovieChat}: From dense token to sparse memory for long video
  understanding.
\newblock In \emph{Proceedings of the IEEE/CVF Conference on Computer Vision
  and Pattern Recognition (CVPR)}, pages 18221--18232, 2024.

\bibitem[Sur{\'\i}s et~al.(2023)Sur{\'\i}s, Menon, and Vondrick]{vipergpt}
D{\'\i}dac Sur{\'\i}s, Sachit Menon, and Carl Vondrick.
\newblock {ViperGPT}: Visual inference via python execution for reasoning.
\newblock In \emph{Proceedings of the IEEE/CVF International Conference on
  Computer Vision (ICCV)}, pages 11854--11864, 2023.

\bibitem[Tang et~al.(2025)Tang, Qiu, Xie, Tian, Jiao, and Ye]{aks}
Xi~Tang, Jihao Qiu, Lingxi Xie, Yunjie Tian, Jianbin Jiao, and Qixiang Ye.
\newblock Adaptive keyframe sampling for long video understanding.
\newblock In \emph{Proceedings of the IEEE/CVF Conference on Computer Vision
  and Pattern Recognition (CVPR)}, pages 29118--29128, 2025.

\bibitem[{VectifyAI}(2025)]{pageindex}
{VectifyAI}.
\newblock {PageIndex}: Document index for vectorless, reasoning-based {RAG}.
\newblock \url{https://github.com/vectifyai/pageindex}, 2025.

\bibitem[Ventura et~al.(2025)Ventura, Yang, Schmid, and Varol]{chapterllama}
Lucas Ventura, Antoine Yang, Cordelia Schmid, and G{\"u}l Varol.
\newblock {Chapter-Llama}: Efficient chaptering in hour-long videos with
  {LLMs}.
\newblock In \emph{Proceedings of the IEEE/CVF Conference on Computer Vision
  and Pattern Recognition (CVPR)}, pages 18947--18958, 2025.

\bibitem[Wang et~al.(2025{\natexlab{a}})Wang, He, Hong, Cheng, Zhang, Qi, Gu,
  Huang, Xu, Dong, Ding, and Tang]{lvbench}
Weihan Wang, Zehai He, Wenyi Hong, Yean Cheng, Xiaohan Zhang, Ji~Qi, Xiaotao
  Gu, Shiyu Huang, Bin Xu, Yuxiao Dong, Ming Ding, and Jie Tang.
\newblock {LVBench}: An extreme long video understanding benchmark.
\newblock In \emph{Proceedings of the IEEE/CVF International Conference on
  Computer Vision (ICCV)}, pages 22958--22967, 2025{\natexlab{a}}.

\bibitem[Wang et~al.(2024)Wang, Zhang, Zohar, and Yeung-Levy]{videoagent_wang}
Xiaohan Wang, Yuhui Zhang, Orr Zohar, and Serena Yeung-Levy.
\newblock {VideoAgent}: Long-form video understanding with large language model
  as agent.
\newblock In \emph{Proceedings of the European Conference on Computer Vision
  (ECCV)}, Lecture Notes in Computer Science, pages 58--76. Springer, 2024.

\bibitem[Wang et~al.(2025{\natexlab{b}})Wang, Yu, Stengel-Eskin, Yoon, Cheng,
  Bertasius, and Bansal]{videotree}
Ziyang Wang, Shoubin Yu, Elias Stengel-Eskin, Jaehong Yoon, Feng Cheng, Gedas
  Bertasius, and Mohit Bansal.
\newblock {VideoTree}: Adaptive tree-based video representation for {LLM}
  reasoning on long videos.
\newblock In \emph{Proceedings of the IEEE/CVF Conference on Computer Vision
  and Pattern Recognition (CVPR)}, pages 3272--3282, 2025{\natexlab{b}}.

\bibitem[Wu et~al.(2024)Wu, Li, Chen, and Li]{longvideobench}
Haoning Wu, Dongxu Li, Bei Chen, and Junnan Li.
\newblock {LongVideoBench}: A benchmark for long-context interleaved
  video-language understanding.
\newblock In \emph{Advances in Neural Information Processing Systems
  (NeurIPS)}, 2024.

\bibitem[Xiao et~al.(2024)Xiao, Yao, Li, and Chua]{nextgqa}
Junbin Xiao, Angela Yao, Yicong Li, and Tat~Seng Chua.
\newblock Can {I} trust your answer? visually grounded video question
  answering.
\newblock In \emph{Proceedings of the IEEE/CVF Conference on Computer Vision
  and Pattern Recognition (CVPR)}, pages 13204--13214, 2024.

\bibitem[Yang et~al.(2023)Yang, Nagrani, Laptev, Sivic, and
  Schmid]{vidchapters}
Antoine Yang, Arsha Nagrani, Ivan Laptev, Josef Sivic, and Cordelia Schmid.
\newblock {VidChapters-7M}: Video chapters at scale.
\newblock In \emph{Advances in Neural Information Processing Systems (NeurIPS),
  Datasets and Benchmarks Track}, 2023.

\bibitem[Ye et~al.(2025)Ye, Wang, Sun, Chandrasegaran, Durante, Eyzaguirre,
  Bisk, Niebles, Adeli, Fei-Fei, Wu, and Li]{tstar}
Jinhui Ye, Zihan Wang, Haosen Sun, Keshigeyan Chandrasegaran, Zane Durante,
  Cristobal Eyzaguirre, Yonatan Bisk, Juan~Carlos Niebles, Ehsan Adeli,
  Li~Fei-Fei, Jiajun Wu, and Manling Li.
\newblock {T*}: Re-thinking temporal search for long-form video understanding.
\newblock In \emph{Proceedings of the IEEE/CVF Conference on Computer Vision
  and Pattern Recognition (CVPR)}, pages 8579--8591, 2025.

\bibitem[Yin et~al.(2026)Yin, Meng, Chen, Ding, Shao, and Yu]{videoarm}
Yufei Yin, Qianke Meng, Minghao Chen, Jiajun Ding, Zhenwei Shao, and Zhou Yu.
\newblock {VideoARM}: Agentic reasoning over hierarchical memory for long-form
  video understanding.
\newblock In \emph{Proceedings of the IEEE/CVF Conference on Computer Vision
  and Pattern Recognition (CVPR)}, 2026.

\bibitem[Yu et~al.(2023)Yu, Cho, Yadav, and Bansal]{sevila}
Shoubin Yu, Jaemin Cho, Prateek Yadav, and Mohit Bansal.
\newblock Self-chained image-language model for video localization and question
  answering.
\newblock In \emph{Advances in Neural Information Processing Systems
  (NeurIPS)}, 2023.

\bibitem[Yu et~al.(2025)Yu, Jin, Wang, Chen, Jin, Zuo, Xu, Sun, Zhang, Wu,
  Zhang, and Sun]{framevoyager}
Sicheng Yu, Chengkai Jin, Huanyu Wang, Zhenghao Chen, Sheng Jin, Zhongrong Zuo,
  Xiaolei Xu, Zhenbang Sun, Bingni Zhang, Jiawei Wu, Hao Zhang, and Qianru Sun.
\newblock {Frame-Voyager}: Learning to query frames for video large language
  models.
\newblock In \emph{International Conference on Learning Representations
  (ICLR)}, 2025.

\bibitem[Zhang et~al.(2024{\natexlab{a}})Zhang, Lu, Islam, Wang, Yu, Bansal,
  and Bertasius]{llovi}
Ce~Zhang, Taixi Lu, Md~Mohaiminul Islam, Ziyang Wang, Shoubin Yu, Mohit Bansal,
  and Gedas Bertasius.
\newblock A simple {LLM} framework for long-range video question-answering.
\newblock In \emph{Proceedings of the 2024 Conference on Empirical Methods in
  Natural Language Processing (EMNLP)}, pages 21715--21737, 2024{\natexlab{a}}.

\bibitem[Zhang et~al.(2026{\natexlab{a}})Zhang, Wang, Pan, Oguntola, Wagh, Wu,
  Wakaki, Bansal, and Bertasius]{videotreesearch}
Ce~Zhang, Ziyang Wang, Yulu Pan, Oluwatumininu Oguntola, Pranav Wagh, Qiyu Wu,
  Hiromi Wakaki, Mohit Bansal, and Gedas Bertasius.
\newblock Searching videos as trees: Self-correcting agents for grounded long
  video {QA}.
\newblock \emph{arXiv:2607.16189}, 2026{\natexlab{a}}.

\bibitem[Zhang et~al.(2026{\natexlab{b}})Zhang, Li, Zhang, Zhang, Liu, Yao, Xu,
  Zheng, Chen, Zhang, et~al.]{zhang2025system}
Duzhen Zhang, Zhong-Zhi Li, Ming-Liang Zhang, Jiaxin Zhang, Zengyan Liu, Yuxuan
  Yao, Haotian Xu, Junhao Zheng, Xiuyi Chen, Yingying Zhang, et~al.
\newblock From system 1 to system 2: A survey of reasoning large language
  models.
\newblock \emph{IEEE Transactions on Pattern Analysis and Machine
  Intelligence}, 48\penalty0 (3):\penalty0 3335--3354, 2026{\natexlab{b}}.
\newblock \doi{10.1109/TPAMI.2025.3637037}.

\bibitem[Zhang et~al.(2024{\natexlab{b}})Zhang, Zhang, Li, Zeng, Yang, Zhang,
  Wang, Tan, Li, and Liu]{longva}
Peiyuan Zhang, Kaichen Zhang, Bo~Li, Guangtao Zeng, Jingkang Yang, Yuanhan
  Zhang, Ziyue Wang, Haoran Tan, Chunyuan Li, and Ziwei Liu.
\newblock Long context transfer from language to vision.
\newblock \emph{arXiv preprint arXiv:2406.16852}, 2024{\natexlab{b}}.

\bibitem[Zhang et~al.(2025)Zhang, Jia, Guo, Li, Li, Li, and Lu]{dvd}
Xiaoyi Zhang, Zhaoyang Jia, Zongyu Guo, Jiahao Li, Bin Li, Houqiang Li, and Yan
  Lu.
\newblock Deep video discovery: Agentic search with tool use for long-form
  video understanding.
\newblock In \emph{Advances in Neural Information Processing Systems
  (NeurIPS)}, 2025.

\bibitem[Zhou et~al.(2025)Zhou, Shu, Zhao, Wu, Liang, Xiao, Qin, Yang, Xiong,
  Zhang, Huang, and Liu]{mlvu}
Junjie Zhou, Yan Shu, Bo~Zhao, Boya Wu, Zhengyang Liang, Shitao Xiao, Minghao
  Qin, Xi~Yang, Yongping Xiong, Bo~Zhang, Tiejun Huang, and Zheng Liu.
\newblock {MLVU}: Benchmarking multi-task long video understanding.
\newblock In \emph{Proceedings of the IEEE/CVF Conference on Computer Vision
  and Pattern Recognition (CVPR)}, pages 13691--13701, 2025.

\bibitem[Zohar et~al.(2025)Zohar, Li, Marafioti, and Wang]{timescope}
Orr Zohar, Rui Li, Andres Marafioti, and Xiaohan Wang.
\newblock {TimeScope}: How long can your video large multimodal model go?
\newblock Hugging Face blog,
  \url{https://huggingface.co/blog/timescope-video-lmm-benchmark}, jul 2025.

\end{thebibliography}

\end{document}